\documentclass[conference]{IEEEtran}
\usepackage{amsmath,amssymb}
\usepackage{graphicx}
\usepackage{booktabs}
\usepackage{multirow}
\usepackage{url}
\usepackage{cite}
\begin{document}

\title{Jamming Utilization: An Evaluation Hazard\\
in Learned Frequency-Hopping Receivers}

\author{
\IEEEauthorblockN{Mishri Bhavsar, Kush Mehta, Preya Parikh, Sachin Gajjar}
\IEEEauthorblockA{Department of Electronics and Communication Engineering,
Institute of Technology, Nirma University, Ahmedabad\\
Email: 23bec022@nirmauni.ac.in, 23bec096@nirmauni.ac.in,
23bec148@nirmauni.ac.in, sachin.gajjar@nirmauni.ac.in}
}
\maketitle

\begin{abstract}
Jamming utilization, which is deliberately treating a reactive jammer's emission as a favourable signal for frequency detection, is an established anti-jamming technique, and reported performance that is improving with jammer power is its known signature. We are showing that the same mechanism is arising unintentionally in a conventionally trained learned hop detector, and here it is not functioning as a technique but as an evaluation hazard, since it is silently inflating the metric by which the receiver gets judged. Our energy-pattern hop detector is reporting higher accuracy when a follower jammer is running (0.842) than when no jammer is present at all (0.712), and this is happening because the detector is reporting the slot carrying the most distinctive energy, which is the jammer's target, and it is getting scored correct exactly when the jammer happens to guess right. When we are restricting the evaluation to packets where the jammer targeted a decoy, so that agreeing with the jammer is guaranteed to be wrong, the same detector is finding the true hop on only 1.8\% of packets, which is statistically indistinguishable from the 1.6\% chance level of a 64-slot band. We are also showing that this signature reverses the apparent ranking between attacks, since the follower jammer, despite using less energy than a barrage jammer, is producing the stronger evaluation distortion, and we are recommending that any learned frequency-hopping receiver evaluated against a reactive jammer should report a decoy-conditioned control alongside raw accuracy.
\end{abstract}


\section{Introduction}

Satellite Internet-of-things working over direct-to-device links in license free ISM spectrum must operate under tight constraints: limited power and compute,  uncoordinated multi-user interference from co-channel devices, deliberate jamming and no infrastructure which could provide information on where in band the next packet would arrive. Frequency hopping remains the standard structural solution to the interference and interception problems by spreading transmissions across the band, and has a long record in spread-spectrum system design~\cite{olama2015dsffh}. It does not eliminate but rather relocates the difficulty: blind hop synchronization must succeed before channel estimation, interference cancellation and payload decoding begins. 

Learned receivers are the best fit. Small convolutional classifiers over time-frequency representations recognize signals without prior knowledge of their statistics or features~\cite{tekbiyik2021scf}, and lightweight versions of these classifiers run on SoC architectures~\cite{wei2023amcfamily}. Our own hop-detector network using 4657 parameters, reaches roughly seven packets in ten at 10\,dB SNR with one co-band interferer. The question that actually matters for contested link is how it behaves under attack and the conventional answer to the question is to report hop or sequence estimation with a jammer active~\cite{fhseq2023,fhsyncrl2025}. 

There is a specific reason to distrust that number, and it comes from the anti-jamming literature itself. Jamming utilization~\cite{liu2023jamutil} begins from the observation that a follower jammer must place energy where the victim is, and therefore marks the victim's slot. Receivers built on this principle report performance that improves as jammer power rises. Our contribution begins from the observation that this signature is not exclusive to receivers designed to produce it. A detector trained the conventional way, with no prior data of the jammer, reports better accuracy at 10\,dB with a follower jammer present($0.842$) than with none ($0.712$). Switching the attack on improves the number by which the receiver is judged, by thirteen points. The mechanism is short: an energy-pattern classifier reports the loudest distinctive slot, a follower jammer makes its own target that slot, and whenever the jammer guesses correctly its target is the true hop.
\section{Related Work}
\label{sec:related}
\subsection{Jamming utilization}
Liu \emph{et al.}~\cite{liu2023jamutil} proposed that rather than evading a reactive jammer, the receiver considers its output as a favorable factor for frequency detection, and reports that communication performance improves as jamming power rises. Multi-sequence frequency-hopping systems~\cite{imsfh2025} learn the jammer's behavior with a neural network and use its output as a positive factor in frequency determination. The physical basis is simple once stated: a follower jammer must place energy where the victim is, so its emission marks the victim's slot. 
This is the classical mechanism~\cite{poisel2011ew}. The primary advantage of follower jammer lies in its energy efficiency.  It concentrates power in a single slot rather than spreading it across the spectrum. This gives equivalent disruption while consuming a fraction of radiated energy. In our configuration,  
at $F=64$ the follower expends $8.65\times$ less total energy than barrage.
In~\cite{liu2023jamutil,imsfh2025} the effect is engineered, measured deliberately, and reported as a benefit. In our application we observed a hop detector trained in conventional way, with no knowledge of jammer. 
\subsection{Evaluation practice for learned hopping receivers}
Conventionally, learned frequency-hopping receivers are evaluated by sequence estimation accuracy with a jammer active. Recent studies report parameter estimation accuracy of nearly 100\% under jamming environments above signal-to-jamming ratio of  $-6$\,dB~\cite{fhseq2023} and learned synchronization for satellite links is an active area~\cite{fhsyncrl2025,followerdrl2023}. However, none of these report a control that would differentiate hop detection from jammer detection. Classical blind frequency-hopping parameter estimation has long treated separation of the hopping signal from interference as the central difficulty~\cite{mssc2021}. The replaced learned receivers inherited the difficulty without inheriting the control. 
 
In general machine-learning terms this is referred as shortcut learning~\cite{geirhos2020shortcut}: a model relying on a spurious feature is accurate yet not better than chances where the feature might be absent or inverted. The standard correction is subgroup or worst-group metric~\cite{sagawa2020group}. Vulnerability detection~\cite{risse2024benchmark} documents comparable inflation of reported security performance. In the usual formation the strength of spurious correlation is a property of dataset, fixed once collected. In our setting it is placed by an adversary at runtime. The adversary therefore sets the reported score, sweeping the follower jammer's probability making the reported accuracy an affine function of a parameter belonging entirely to the attacker.
\subsection{Components}
The cancellation stage follows the model-based tradition of DeepSIC~\cite{shlezinger2020deepsic}. It replaces the classical successive interference cancellation per-iteration blocks with learned modules. The hop detector is an ordinary energy-pattern classifier of depthwise-separable blocks and its parameter budget is comparable to published lightweight radio classifiers~\cite{wei2023amcfamily,tekbiyik2021scf}. Deep joint source--channel coding is motivated by graceful degradation where separate schemes exhibit cliff effects~\cite{bourtsoulatze2019deepjscc}. 

\section{Experimental Setup}
\label{sec:setup}
This section is detailing the simulation framework, neural network dimensions and evaluation protocols used for validating the methodology.

\subsection{Architectures}
A three block CNN architecture over the wide band having 4657 parameters and the channel width of $2{\to}8{\to}16{\to}16$ has been implemented across three blocks of Sec.~IV-D and encoder is having 709 parameters and widths of $1{\to}16{\to}32$. Decoder is having 1297 parameters, which mirrors encoder with resize-convolution up-sampling. Cancellation is of 2304 parameters per
iteration, 9216 total across the deployed $N_{\mathrm{it}}{=}4$ and sized for the worst grid cell (three interferers plus a jammer). 

\subsection{Training}
Both codec and decoders use a batch size 64. Detector training is(Sec.~IV-F)
randomizing jammer power over $[-5,15]$\,dB, following probability over $[0,1]$, interferer count over $\{0,1,2,3\}$, and interferer power over $[-6,0]$\,dB. Both of setups draw minibatches from a
pre-generated pool instead of simulating per step as
batch cost orders have a higher magnitude cost compared to 
gradient step. The quantization to int8 is done via eager-mode QAT on ONEDNN backend which follows the standard workflow of fuse, prepare, fine-tune and convert. The codec is fine-tuned for 1500 steps for learning rate of $10^{-4}$ and the detector for 600 steps for $5{\times}10^{-4}$.

\subsection{Evaluation grid}
The evaluation grid is of 72 cells having SNR$\in\{-5,0,5,10,15,20\}$\,dB $\times$ jammer
$\in\{$off,\,low,\,high$\}$ $\times$ $K\in\{0,1,2,3\}$ with the default operating point of 10\,dB, $K{=}1$ at $-3$\,dB and jammer at 10\,dB with 
$p_{\mathrm f}{=}0.85$.
Each hop detection cell has $512{\times}8{=}4096$
packets and a sample size large enough to matter ($n{\approx}625$).
Three sweeps were conducted for SNR at fixed jammer power; $p_{\mathrm f}\in\{0,.25,.5,.75,1\}$
at 10\,dB (Fig.~2); JSR $\in\{-10,\dots,20\}$\,dB (Fig.~3). $t$ is recorded by
the simulator for scoring purpose and never is input to any of the receiver stage.
Conditional detection is a small-sample binomial ($\sim$15\% of packets
qualify at $p_{\mathrm f}{=}0.85$); we reported raw counts,
Clopper-Pearson 95\% intervals, and one-sided $p$-values and claim
below chance behavior only where interval excludes chance.

\subsection{Baselines and reproducibility}
Matched bandwidth comparator (rate-1/16 repetition) shares payload bits,
pilot, CSI/equalizer, interference/jammer draw and generator-seeded channel realizations with codec, which differs only in bit-to-symbol map where genie hop has been used in both schemes. Every number is emitted by a named script into a named CSV file having 102 tests. All runs are on CPU on PyTorch 2.11 with the ONEDNN backend; quantization figures are backend-dependent while everything else is seed-determined and hardware-independent.

\section{Methodology and Implementation Flow}
\label{sec:method}
\begin{figure*}[t]
\centering
\includegraphics[width=0.9\textwidth]{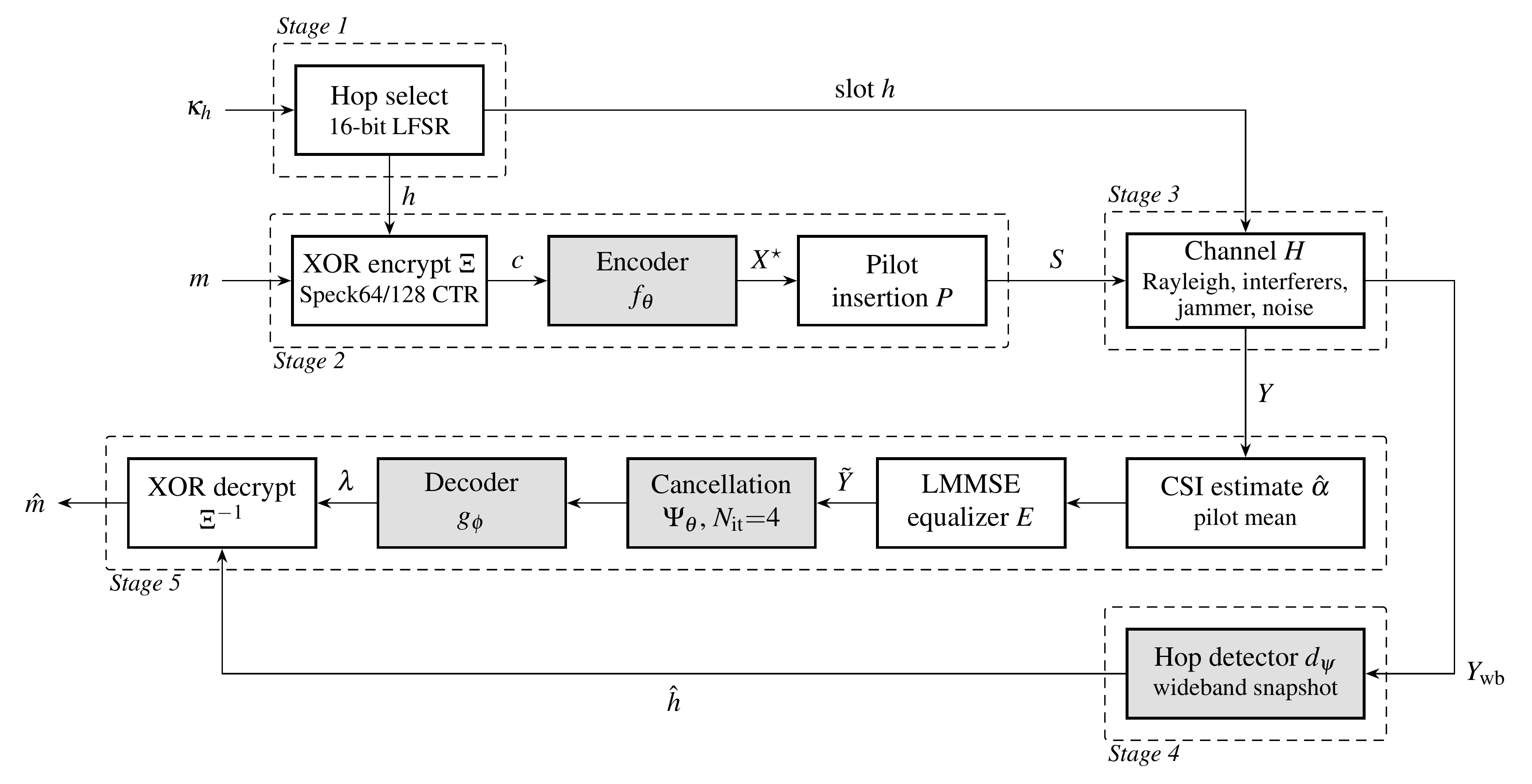}
\caption{Five-stage pipeline. Shaded blocks are learned and all others are fixed maps. The detected hop $\hat{h}$ selects the decryption keystream, so a hop error corrupts the whole payload.}
\label{fig:pipeline}
\end{figure*}

The methodology has been described in a five stage pipeline in (Fig.~\ref{fig:pipeline}) ranging from key-driven hop selection, payload encryption and learned encoding, channel transmission, blind hop detection and receiver-side estimation/cancellation/decoding. Only
the encoder $f_\theta$, cancellation network $\Psi_\theta$, decoder $g_\phi$
and detector $d_\psi$ are learned. 
The cipher $\Xi$, pilot insertion $\mathcal{P}$ and equalizer $\mathcal{E}$ are fixed, non-differentiable maps outside the training graph. Stage 4 is of blind implementation where it only sees the wideband
snapshot and not $h$ so that $\hat h$ is honest estimation and stage 5 can decrypt using $\hat h$ and coupling synchronization error to decryption error (Sec.~\ref{sec:mixing-model}). The forward map is
\begin{equation}
\hat{\mathbf{m}} = \Xi_{\hat h,\nu}^{-1}\circ g_\phi \circ \Psi_\theta \circ
\mathcal{E}\circ\mathcal{H}\circ\mathcal{P}\circ f_\theta \circ
\Xi_{h,\nu}(\mathbf{m}).
\label{eq:composite}
\end{equation}

\subsection{Stage 1: Key-Driven Hop Selection}
A 16-bit Linear Feedback Shift Register (LFSR) seeded by a hop root key $\kappa_h$ drives hop selection:
$s_n = \mathcal{T}(s_{n-1})$,
$\mathcal{T}(s) = (s\!\gg\!1)\vee(\pi(s\wedge\tau)\!\ll\!15)$, $h_n = s_n \bmod F$ ($F{=}64$). The tap mask $\tau=\mathtt{0x002D}$ (bits
$\{0,2,3,5\}$) is fixed with requirement of $\tau_0{=}1$ as it is necessary and sufficient for $\mathcal{T}$ to be bijective; with its absence the reachable state set collapses geometrically and the hop sequence loses key dependence. This gives single maximal period cycle ($2^{16}{-}1$) of near-uniform slot
occupancy ($d_{\mathrm{TV}}<1.6\times10^{-5}$ from uniform).

\subsection{Stage 2: Payload Protection and Learned Encoding}
Encryption is done via payload bits protected with Speck64/128 in counter mode:
\begin{equation}
\mathbf{k}_{h,\nu} = \big\|_{j} \mathrm{Speck}_\kappa\big(\nu\|(h\!\ll\!26)\vee j\big),
\quad \mathbf{c}=\mathbf{m}\oplus\mathbf{k}_{h,\nu}.
\label{eq:ctr}
\end{equation}
The packet counter $\nu$ is a mandatory, monotonic 32-bit packet counter as $F{=}64$ and keying on $h$ alone makes two packets sharing a slot a two-time pad within
$\mathcal{O}(\sqrt F)\!\approx\!8$ packets. Both of the $h,\nu$ travel in the header in clear and only $\kappa$ is secret.

Encoding is done via $f_\theta$ being a two block depthwise separable CNN
($1\!\to\!C_m\!\to\!C$ channels, $\sigma{=}(1,2)$) mapping of
$\mathbf{c}\in\mathbb{F}_2^{N_b}\to\mathbf{X}\in\mathbb{R}^{C\times L}$, with the bounding of ReLU6 for int8 stability. Activation confines
$\mathbf{X}$ to the non-negative orthant so it has been centered before normalizing,
\begin{equation}
\mathbf{X}^\star = (\mathbf{X}-\mu_X\mathbf{1})/\sigma_X,
\label{eq:center}
\end{equation}
This avoids an otherwise unavoidable 3.01\,dB power loss to a non-informative DC term. A constant pilot block
$\mathbf{P}=\mathbf{1}_{C\times L_p}$ is prepended,
$\mathbf{S}=[\mathbf{P}\ \mathbf{X}^\star]$ at $11.1\%$ symbol overhead ($18.0$ channel uses/bit, $16.0$ payload-bearing).

\subsection{Stage 3: Channel and Interference}
Detection and codec training uses two \emph{separate}, not combined channel
realizations. The wideband snapshot ($F$ subbands $\times$ $T$ samples) for
hop detection is
\begin{equation}
Y_{v\ell}=\alpha_{\mathrm{wb}}s_\ell\mathbb{1}[v{=}h]+\textstyle\sum_k\beta_k
u^{(k)}_\ell\mathbb{1}[v{=}v_k]+J_{v\ell}+\eta_{v\ell}+\iota_{v\ell},
\label{eq:wb}
\end{equation}
It models block-Rayleigh fading, $K$ is independently-slotted BPSK interferers and a barrage or slot following reactive jammer (target $t{=}h$ w.p.\
$p_{\mathrm f}$). The follower reaches equal disruption at $8.65\times$ lower energy than barrage. The narrowband, differentiable channel for codec training is
\begin{equation}
\mathbf{Y}=\alpha\mathbf{S}+\textstyle\sum_k\alpha_k\mathbf{U}_k\sqrt{P_I}
+\alpha_J\mathbf{U}_J\sqrt{P_J}+\mathbf{N},\quad
\sigma_n^2=\frac{\mathbb{E}[\alpha^2S^2]}{10^{\mathrm{SNR}_{\mathrm{dB}}/10}},
\label{eq:nb}
\end{equation}
here $\alpha\sim\mathcal{N}(0,\tfrac12)$ is a real valued (block constant,
$\chi^2_1$ gain pessimistic relative to complex Rayleigh but valid for comparison in the model) and unstructured Gaussian noise, which prevents evaluating cancellation performance in this channel (that ablation required is addressed separately in Sec.~\ref{sec:s5}).

\subsection{Stage 4: Blind Hop Detection}
The detector $d_\psi$ is a 3 block 2-D CNN over (frequency, time) with kernels sizes of
$k_t{=}(7,5,3)$ and strides $\sigma_t{=}(4,4,2)$ contracting $256{\to}8$ before
global pooling layer and a $1{\times}1$ head,
$\hat h=\arg\max_v[d_\psi(\mathbf{Y}_{\mathrm{wb}})]_v$.
Using unit stride and padding in frequency makes the map shift equivariant with a receptive field of $\pm3$
bins so no learned permutation ties slot identity to class index. However, time-averaging means only signatures that survive global pooling are exploitable thus $d_\psi$ is fundamentally an energy-pattern classifier.

\subsection{Stage 5: Receiver Chain}
\label{sec:s5}
The pilot is giving sample-mean CSI estimation of $\hat\alpha=\frac{1}{pN_p}\sum
Y_{p}$ (unbiased, $\mathrm{MSE}=\mathcal{O}(1/N_p)$), fed into a
Tikhonov-regularized (LMMSE) equalizer rather than zero-forcing for bounding gain ($\hat\alpha\!\to\!0$):
\begin{equation}
\tilde{\mathbf{Y}}=\frac{\hat\alpha}{\hat\alpha^2+\varepsilon}\mathbf{Y}_d,
\quad \varepsilon^\star=\sigma_n^2+\textstyle\sum_kP_k+P_J.
\label{eq:mmse}
\end{equation}
$N_{\mathrm{it}}{=}4$ learned cancellation stages are refining the residual,
\begin{equation}
\mathbf{R}_i=\mathbf{R}_{i-1}-\Psi_\theta^{(i)}(\mathbf{R}_{i-1}),\quad
\mathbf{R}_0=\tilde{\mathbf{Y}},
\label{eq:sic}
\end{equation}
This cancellation step is not helping under the i.i.d. Gaussian interference model defined in
(\ref{eq:nb})and testing this claim properly requires the structured, BPSK-modulated interference from (\ref{eq:wb}) plus an interference-constrained control, which is not a simple sign flip ablation. The decoder $g_\phi$ which is using resize-convolution upsampling to avoid the transposed-conv quantization and checkerboard artifacts, is emitting $\lambda$ and we are hard deciding and decrypting this using the detected hop $\hat{\mathbf{m}}=\mathbb{1}[\boldsymbol\lambda{>}0]\oplus
\mathbf{k}_{\hat h,\nu}$.

\subsection{Training}
The codec ($f_\theta,\Psi_\theta,g_\phi$) minimizes expected BCE over
$(\mathbf m,\varsigma,\mathcal H)$ with $\varsigma{=}(\mathrm{SNR},K,P_I,P_J)$
redrawn per step, $\mathrm{SNR}\sim\mathcal U(-5,20)$dB. Detector
minimizes cross-entropy over slots under two randomized setups which are clean
($K{=}1$, $-3$dB, no jammer) and robust (jammer type, power, $p_{\mathrm f}$,
$K$ all randomized) with $t$ never used as supervision. Both use Adam
(codec: lr $10^{-3}$, 6000 steps; detector: lr $2{\times}10^{-3}$, 800 steps
over a 7680-example pool).

\subsection{Evaluation Protocol}
\label{sec:metrics}
Beyond raw accuracy $A{=}P(\hat h{=}h)$, adversary agreement has been reported
$\Gamma{=}P(\hat h{=}t)$ and conditional detection
$D{=}P(\hat h{=}h\mid t{\ge}0,t{\ne}h)$ metric is restricted to decoy targeted packets so that metric capture cannot be masked as genuine detection. Since
\begin{equation}
A(p_{\mathrm f})=D+p_{\mathrm f}(C_1-D),\quad
C_1\triangleq P(\hat h{=}h\mid t{=}h),
\label{eq:decomp}
\end{equation}
fitting $A$ vs.\ $p_{\mathrm f}$ yields (intercept, slope)
$=(D,C_1{-}D)$: a receiver that learned the task shows large intercept,
small slope. End-to-end BER is accounting for coupling between hop error and keystream mismatch,
\begin{equation}
\mathrm{BER}=p\,\mathrm{BER_g}+(1-p)\big[\mathrm{BER_g}+\bar\delta
-2\,\mathrm{BER_g}\bar\delta\big],
\label{eq:mixing}
\end{equation}
\label{sec:mixing-model}
which for $p$ set to raw accuracy overstates payload quality under a follower jammer for same reason raw accuracy overstates detector
quality; $p$ is replaced by $D$ in the setup.

\section{Results}
\label{sec:capture}
\label{sec:negative}

\subsection{Evaluation Metrics and Protocol}
\label{sec:metrics}

Two properties of the receiver matter for reading the tables. The hop detector
is a small convolutional classifier over the wideband snapshot whose frequency
axis is held at stride 1, so that output unit $f$ corresponds to slot $f$ by
construction. It is an \emph{energy-pattern} classifier: beyond whatever
temporal structure survives pooling, it has no mechanism for telling signal
energy apart from jammer energy. And we evaluate two detectors, identical in
every respect except the data they saw. The \textbf{clean} setup is the
conventional recipe, trained on jammer-free data with light interference,
so the model meets a jammer for the first time at test. The robust
setup re-randomizes SNR, jammer type, jammer power, follow probability and
interferer count per batch, putting jamming inside the training distribution.

Let $h$ be the true hop, $\hat h$ the detector's output, and $t$ the slot the
jammer put its power on ($t=-1$ when no jammer is present). We report three
numbers on the same packets:
\[
\text{accuracy}=P(\hat h = h),\qquad
\text{capture}=P(\hat h = t),
\]
\[
\text{conditional detection}=P(\hat h = h \mid t \ge 0,\; t \ne h).
\]
The first is what gets reported conventionally. The second asks whether the
detector is simply following the jammer. The third is the one that settles it:
it looks only at packets where the jammer aimed at a decoy, so agreeing with
the jammer is guaranteed wrong and cannot be scored as a success. Chance is
$1/64 = 0.016$.

Conditional detection is a small-sample binomial, since only decoy-targeted
packets count, about 15\% of them at $p_{\mathrm{f}}=0.85$. We therefore
report Clopper--Pearson intervals on every such cell and give one-sided
binomial $p$-values wherever a claim rests on a comparison with chance.

One caveat belongs with the metric rather than with any result. Computing it
needs $t$, the slot the jammer chose, which the simulator records for scoring
and never shows to any receiver stage. It is an evaluation instrument, not
something a deployed receiver could compute.

\subsection{Effect of Jammer Presence on Reported Accuracy}
\label{sec:res-capture}

\begin{table}[t]
\centering
\caption{Hop detection at 10\,dB SNR, $K{=}1$. Jammers at 10\,dB; follower at
$p_{\mathrm{f}}{=}0.85$. Chance $=1/64=0.016$. Conditional detection shown with
its 95\% Clopper--Pearson interval ($n=625$ decoy-targeted packets).}
\label{tab:capture}
\begin{tabular}{llccc}
\toprule
Training & Jammer & Accuracy & Capture & Cond.\ detect. \\
\midrule
\multirow{3}{*}{clean}
 & none     & 0.712 & -- & -- \\
 & barrage  & 0.065 & -- & -- \\
 & follower & 0.842 & 0.988 & 0.018 [.009,.031] \\
\midrule
\multirow{3}{*}{robust}
 & none     & 0.680 & -- & -- \\
 & barrage  & 0.095 & -- & -- \\
 & follower & 0.775 & 0.845 & 0.229 [.196,.264] \\
\bottomrule
\end{tabular}
\end{table}

Table~\ref{tab:capture} is the paper's central result, and the quickest way to
read it is to compare two numbers in the same row. The clean-trained detector
scores $0.712$ accuracy with no jammer present and $0.842$ with a follower
jammer running. Turning the attack on improves the number the receiver is
judged by, by 13 points. Nothing about the receiver changed between those two
measurements; the jammer simply supplied a bright marker that the detector
reads and that the metric rewards whenever the jammer aimed correctly.

The other two columns say why. Capture is $0.988$: the detector reports the
jammer's target slot almost every time. Restricted to the packets where that
target was a decoy, conditional detection is $0.018$, with a 95\% interval of
$[0.009,0.031]$ against a chance level of $0.016$. Once the jammer's
contribution is taken away, nothing is left: the detector has no independent
ability to find hops at this operating point.

We are careful about what that does and does not establish. The interval
straddles chance ($11$ successes in $625$ trials, one-sided $p=0.72$), so these
data do not support a claim that conditional detection is \emph{below} chance
here. Indistinguishable from chance is enough for the argument, and it is what
we claim. Below-chance behaviour does appear, but only at high jammer power,
and we report it there (Sec.~\ref{sec:power}).

Read by accuracy alone the follower ($0.842$) looks far gentler than barrage
($0.065$), and the natural conclusion is that spreading jamming energy is the
stronger attack. Conditional detection reverses that ranking: the follower
removes the detector's hop information entirely while barrage merely degrades
it, and it does so while emitting $8.65\times$ less total energy. The cheap
attack is the dangerous one, and raw accuracy hides it.

\subsection{Accuracy as a Function of Follower Probability}
\label{sec:res-sweep}

\begin{figure}[t]
\centering
\includegraphics[width=0.90\linewidth]{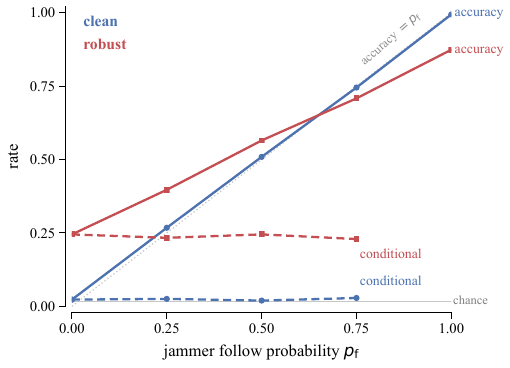}
\caption{Reported accuracy (solid) and conditional detection (dashed)
against the jammer's follow probability at 10\,dB. Conditional detection is
undefined at $p_{\mathrm{f}}{=}1$, where no decoy-targeted packets exist.}
\label{fig:capture}
\end{figure}

If a detector is really reporting the jammer's target, its accuracy ought to
track how often the jammer guesses right. Fig.~\ref{fig:capture} sweeps the
follow probability and finds exactly that. For the clean-trained detector,
accuracy over $p_{\mathrm{f}}\in\{0,0.25,0.5,0.75,1.0\}$ runs
$\{0.023,0.268,0.509,0.746,0.995\}$, very nearly the identity map on a
quantity belonging entirely to the attacker. Conditional detection over the
same sweep is $\{0.023,0.025,0.020,0.029\}$: flat, at chance, no trend.

A detector that had genuinely learned the task would show the opposite
signature: conditional detection roughly constant and well above chance, with
accuracy rising only weakly in $p_{\mathrm{f}}$. The robust-trained detector
does precisely that, with accuracy $\{0.245,0.397,0.565,0.709,0.875\}$ and
conditional detection $\{0.245,0.234,0.245,0.229\}$, flat near $0.24$ and about
$15\times$ chance. The two cases are easy to tell apart once conditional
detection is plotted, and impossible to tell apart from accuracy alone.

\subsection{Threshold Behavior of Capture vs. Jammer-to-Signal Ratio}
\label{sec:power}

\begin{figure}[t]
\centering
\includegraphics[width=0.90\linewidth]{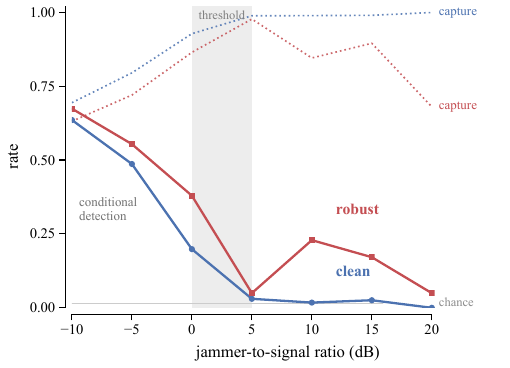}
\caption{Capture (dotted) and conditional detection (solid) against
jammer-to-signal ratio at 10\,dB SNR, $p_{\mathrm{f}}{=}0.85$. Shading marks
the transition band.}
\label{fig:power}
\end{figure}

Capture is fundamentally about which emitter dominates the victim's slot, so
reporting it at one power would leave the obvious question open: is this a
property of energy detectors, or just of a jammer we happened to make 10\,dB
louder than the signal? Fig.~\ref{fig:power} settles
it. Capture rises from about $0.7$ at $-10$\,dB to nearly $1$ for the clean detector from $+5$\,dB upward, while the robust detector's capture stays lower and falls at high jammer-to-signal ratio. The clean detector's conditional detection falls from $0.635$ at $-10$\,dB to chance by $+5$\,dB and to exactly zero at $+20$\,dB, $0$ successes in $625$ trials, one-sided $p = 5.3\times10^{-5}$. That last point is genuinely below chance, and for a specific reason: the detector is no longer guessing, it is reliably selecting a slot guaranteed to be wrong.

The sweep also puts a bound on the defence. Robust training helps but is not
immunity: its conditional detection is $0.674$ at $-10$\,dB and $0.050$ at
$+20$\,dB. ``Partial'' is the right word for it, and this is how partial. We
note that the robust arm is not monotone in jammer power. It dips at
$+5$\,dB and recovers at $+10$\,dB, and with $625$ trials per cell that is
outside sampling noise. We have no explanation, so we report it rather than
smooth it away.

The practical implication is narrow and concrete: any frequency-hopped receiver
whose hop-detection stage is evaluated against a reactive jammer should report
conditional detection, or an equivalent control, alongside accuracy. Otherwise
a fully captured detector is indistinguishable from a working one.

\subsection{Impact of Hop Synchronization Error on Payload BER}
\label{sec:mixing}

Because the payload keystream is derived from the hop index, a synchronization
error is not a graceful degradation. If $\hat h \ne h$ the receiver derives the
wrong keystream and the decrypted payload is approximately uniform, however
cleanly the physical layer delivered the codeword. Measured BER under a forced
wrong hop is $0.4992$ across the grid, which is what that description predicts.
With hop-detection success $p$ and genie-hop BER $\mathrm{BER}_{\mathrm{g}}$,
\begin{equation}
\mathrm{BER}_{\mathrm{real}} \;\approx\; p\,\mathrm{BER}_{\mathrm{g}}
+ (1-p)\cdot\tfrac{1}{2}.
\label{eq:mixing}
\end{equation}
Across the 72-cell grid, with hop-detection success genuinely spanning
$[0.059,1.000]$, (\ref{eq:mixing}) predicts measured BER with RMSE $0.018$ and
$r=0.996$. The obvious alternative form,
$\mathrm{BER}_{\mathrm{real}}-\mathrm{BER}_{\mathrm{g}}=(1-p)/2$,
double-counts $\mathrm{BER}_{\mathrm{g}}$ on the packets whose hop was correct
and gives RMSE $0.157$ on the same data. The two agree when
$\mathrm{BER}_{\mathrm{g}}\approx 0$ and diverge badly otherwise, which is
to say they diverge exactly in the setup a jammed link occupies.

One scope condition travels with this model, and it is really this paper's own
argument applied a second time. The grid behind (\ref{eq:mixing}) uses a
barrage jammer, where raw $p$ is an honest measurement of hop knowledge. Under
a follower, $p$ is inflated by capture, so using it here would overpredict
payload quality for precisely the reason accuracy overpredicts detector
quality. Wherever a follower is present, $p$ in (\ref{eq:mixing}) has to be
replaced by conditional detection. The mixing model needs the honest metric
too.

\subsection{Comparison with Matched-Bandwidth Classical Repetition}
\label{sec:res-codec}

\begin{table}[t]
\centering
\caption{Learned codec vs.\ rate-1/16 repetition at matched bandwidth, averaged
over the 72-cell grid. Genie hop for both arms.}
\label{tab:baseline}
\begin{tabular}{lccc}
\toprule
Jammer & Codec BER & Repetition BER & Cells codec wins \\
\midrule
off  & 0.1222 & 0.0982 & 0/24 \\
low  & 0.1683 & 0.1379 & 0/24 \\
high & 0.2301 & 0.1947 & 0/24 \\
\midrule
all  & 0.1735 & 0.1436 & \textbf{0/72} \\
\bottomrule
\end{tabular}
\end{table}

\begin{figure}[t]
\centering
\includegraphics[width=0.90\linewidth]{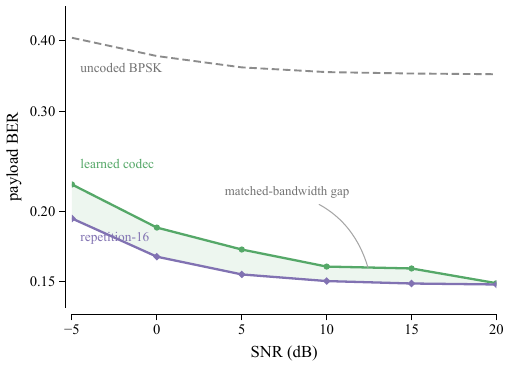}
\caption{Learned codec against classical schemes at matched bandwidth,
genie hop for all arms. Rate-1/16 repetition is the bandwidth-matched
comparator; the uncoded curve is shown for orientation. BER at each SNR is averaged over the jammer and interferer settings.}
\label{fig:baseline}
\end{figure}

Our encoder expands 256 payload bits into 4096 real channel uses, so the fair
classical comparator is rate-1/16 repetition with coherent combining, which
occupies exactly the same bandwidth. Both arms share the payload bits, the
pilot prefix, the CSI estimator and equalizer, and generator-paired channel
realizations; only the mapping between bits and symbols differs, and both use
genie hop knowledge so that hop errors cannot confound the comparison.

Repetition wins in every cell, by 20.8\% relative BER on average
(Table~\ref{tab:baseline}, Fig.~\ref{fig:baseline}). The result is clean rather
than disappointing, and it is worth saying why. At $16\times$ bandwidth
expansion there is very little left for a learned code to contribute, because
repetition alone already delivers $10\log_{10}16 = 12$\,dB of array gain. The
expansion factor was not a design choice; it falls out of the latent width. So
what this measurement establishes is a boundary: at this scale, and in the
bandwidth-rich setup, the classical scheme is the correct engineering answer,
and a learned codec has to justify itself somewhere else. Joint source-channel
coding is expected to pay off where the channel budget is tight.

It is worth being precise about what this does not show. Our payloads are drawn
i.i.d.\ uniform and are encrypted before encoding, so no source redundancy ever
reaches the encoder. Joint source-channel coding earns its name by exploiting
exactly that redundancy, and with none present this experiment measures
channel-coding performance rather than joint source-channel coding. The
negative result is a statement about this system, not about JSCC in general;
testing the stronger claim would need a compressible source, which we have not
run.

\section{Conclusion}

Using a jammer's own emission to help find the signal is a known and sensible
technique and its signature is performance that improves as the jammer gets
stronger. The point of this paper is that the signature is not exclusive to
receivers designed to produce it. A hop detector trained in the ordinary way,
with no knowledge of the jammer at all, shows the same behaviour, and when
it does the improvement is not a capability but a measurement artifact. Our
detector reports higher accuracy under attack (0.842) than in the clear (0.712)
while retaining no independent ability to find hops, and reported accuracy
cannot tell that case apart from a deliberate design that works.

A decoy-conditioned metric can and it costs nothing beyond recording which
slot the jammer targeted, something any simulation already knows. It also
reverses the apparent ranking of the two attacks we studied: the follower,
emitting less energy than barrage, is the more effective one. We
would recommend it, or an equivalent control, wherever a learned
frequency-hopping receiver is evaluated against a reactive adversary, with the
caveat that it is an evaluation instrument and not something a fielded receiver
could compute. Capture has a threshold near $0$\,dB jammer-to-signal ratio and is complete above $+5$\,dB for the clean detector so the hazard belongs to the dominant-jammer setup rather than to energy detectors generally.

\end{document}